\documentclass[11pt]{article}

\usepackage[preprint]{acl}

\usepackage{times}
\usepackage{latexsym}
\usepackage[T1]{fontenc}
\usepackage[utf8]{inputenc}
\usepackage{microtype}
\usepackage{inconsolata}
\usepackage{graphicx}
\graphicspath{{figures/}}
\usepackage{booktabs}
\usepackage{array}
\usepackage{amsmath}
\usepackage{amssymb}
\usepackage{CJKutf8}
\usepackage[cjk]{kotex}

\newcommand{\zh}[1]{\begin{CJK}{UTF8}{gbsn}#1\end{CJK}}
\newcolumntype{L}[1]{>{\raggedright\arraybackslash}p{#1}}
\newcommand{\Tplus}{T1\textsuperscript{+}}
\DeclareUrlCommand\ttname{\urlstyle{tt}}

\title{LLMs Probe, Experts Decide: Disagreement-Guided Taxonomy Refinement}

\author{
Mengyang Qiu\raisebox{-0.1\height}{\includegraphics[height=0.7em]{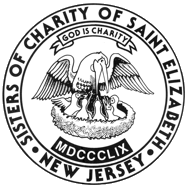}\includegraphics[height=0.7em]{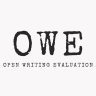}}$^{*}$
\quad Yang Gu\raisebox{-0.1\height}{\includegraphics[height=0.7em]{OWE.png}}
\quad
Jungyeul Park\raisebox{-0.1\height}{\includegraphics[height=0.7em]{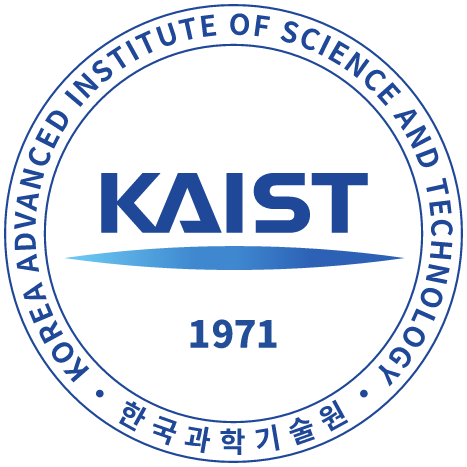}}{\includegraphics[height=0.7em]{OWE.png}}\thanks{Corresponding authors.} \\
\raisebox{-0.1\height}{\includegraphics[height=0.9em]{SEU.png}} Saint Elizabeth University, Morristown, NJ, United States\\
\raisebox{-0.1\height}{\includegraphics[height=0.9em]{OWE.png}} Open Writing Evaluation, Côtes-d'Armor, France\\
\raisebox{-0.1\height}{\includegraphics[height=0.9em]{KAIST}} Korea Advanced Institute of Science \& Technology, Daejeon, South Korea\\
{\tt mqiu@steu.edu} \quad {\tt yang.gu@open-writing-evaluation.info} \quad {\tt jungyeul@kaist.ac.kr}
}

\begin{document}
\maketitle
\begin{abstract}
Annotator disagreement is usually treated as noise, even though its recurrence can signal defects in the annotation taxonomy itself. Finding and repairing such defects is labor-intensive, because each revision cycle traditionally requires a new round of human annotation. The present study introduces Disagreement-Guided Taxonomy Refinement (DGTR), an expert-led method that treats recurrent disagreement among large language models (LLMs) as diagnostic evidence for revising the taxonomy. Multiple LLMs independently annotate the same data, recurrent disagreements are diagnosed, and experts revise the taxonomy and record each revision's expected effect before re-annotation. The method was tested in a controlled retrospective case study, in which five LLMs labeled the same learner edits under three existing versions of a Chinese learner grammatical error taxonomy. Agreement among the five models rose from Fleiss' \(\kappa=0.52\) to $0.72$ on the development set, and the increase held on the test set. In a blind check of the final version, two experts agreed on the major label layers, and model labels largely agreed with their consensus. The findings suggest that LLM disagreement offers scalable, systematic evidence for taxonomy development, with experts deciding which distinctions are worth keeping.\footnote{Code and materials are released at \url{https://github.com/open-writing-evaluation/taxonomy-refinement}.}
\end{abstract}

\section{Introduction}
\label{sec:introduction}

An annotation scheme consists of a taxonomy and a guideline. The taxonomy is the set of labels and the rules that decide between them, and the guideline explains these to annotators. Both are usually fixed before large-scale annotation begins, but their weaknesses often become visible only after annotators disagree, and conventional workflows treat that disagreement as a reliability problem to be minimized \citep{artstein-poesio-2008-survey}. Yet when the same disagreement recurs across items and categories, it can point to defects of the scheme itself, not only of the individual annotators. Such a defect may be an ambiguous definition, a missing decision rule, or a problem in the categories themselves.

A substantial line of work supports reading disagreement as more than noise. Crowd disagreement reflects genuine semantic variation \citep{aroyo-welty-2015-truth}, and human inferences contain reproducible rather than random disagreements \citep{pavlick-kwiatkowski-2019-inherent}. Label variation should be modeled and evaluated rather than collapsed \citep{uma-etal-2021-learning,basile-etal-2021-need}, and observed variation spans plausible disagreement, guideline underspecification, and error \citep{plank-2022-problem}. Of these, underspecification is the one that a revision of the scheme can repair. Scheme construction has long used this insight on a small scale. The classic method develops annotation schemes by repeating pilot annotation, agreement analysis, and guideline revision \citep{pustejovsky-stubbs-2012-natural,hovy-lavid-2010-towards}. The obstacle is labor. Each iteration typically requires another round of expert annotation and adjudication, so in practice the time and labor involved limit how many revision cycles a project can run before large-scale annotation begins.

Large language models (LLMs) lower that cost. LLMs now produce useful annotation across many NLP tasks \citep{gilardi-etal-2023-chatgpt,ziems-etal-2024-large}, though with substantial variability and a continuing need for human validation, particularly for linguistically complex schemes \citep{tan-etal-2024-large,calderon-etal-2025-alternative}. Recent work has begun to use model output to refine annotation instructions. \citet{kim-etal-2026-refining} revise annotation guidelines from discrepancies against existing gold labels, and \citet{kim-yoon-2026-diziner} refine task instructions from the places where several LLMs disagree.

In both cases, however, the label set is held fixed. What is refined is how annotators are instructed to apply it. Defects in the categories themselves cannot be repaired by instructions, for example a missing label, a label that covers different phenomena, or a distinction too fine to apply. Disagreement among models could show where the taxonomy needs to change, at a cost low enough to check every candidate version. But this use carries a risk that guideline refinement does not face. Categories can be revised until annotators agree, removing meaningful distinctions along the way. Using disagreement to revise a taxonomy therefore remains an open question. It requires controlled study, and revision decisions need to stay with human experts.

The present study proposes \textit{Disagreement-Guided Taxonomy Refinement} (DGTR), an expert-led method that treats recurrent disagreement among independent LLM annotators as a probe of the taxonomy. Multiple LLM annotators apply a candidate scheme, their disagreements are located and diagnosed, and human experts revise the taxonomy and its guideline by clarifying definitions, adding decision rules, changing category boundaries or granularity, and adding examples. The models supply evidence at scale, and the experts decide what to change. Each revision is recorded with its expected effect before re-annotation, so it becomes a claim that can fail. A wording-only control separates the effect of changed rules from that of clearer wording. The method is tested in a controlled retrospective case study. Five LLMs labeled the same learner edits under three existing versions of a Chinese learner grammatical error taxonomy. Model disagreement was concentrated where defects had been diagnosed, and agreement rose with each version on two samples that played no part in the revisions.

\section{Disagreement-guided refinement}
\label{sec:dgtr}

DGTR is an iterative method for developing taxonomy-based annotation schemes. In each round, LLMs annotate independently, recurrent disagreement is located, its likely cause is diagnosed, and experts revise the taxonomy. These four steps follow the classic cycle of pilot annotation, agreement analysis, and guideline revision. DGTR adds two requirements. Every revision is recorded with a prediction of what it will change, before the next round of annotation. And controls separate the effect of changed rules from the effect of clearer wording. Rounds continue until agreement stops rising and new revisions no longer move their targets, or until the remaining disagreement is judged to reflect genuine ambiguity. Such disagreement is left in place, because the aim is not to maximize agreement. Human experts then check the last version.

\paragraph{Annotate}

A panel of LLMs applies the current version of the taxonomy to the same instances. Each model annotates independently and sees no other model's output. Across rounds, the instances, the prompt format, the output format, the decoding settings, and the panel are held fixed. Only the taxonomy version changes. A change in agreement can then be attributed to the revision.

Many schemes use multi-part labels. A label may combine a top-level decision, a subtype, and further attributes. We call each part a \emph{layer}. Agreement is measured on the full label and on each layer, because a taxonomy may be clear in one layer and unclear in another. We report observed agreement, which is the share of annotator pairs that agree. We also report chance-corrected inter-annotator agreement as Fleiss' \(\kappa\), or as Krippendorff's \(\alpha\) where not every annotator assigns a label \citep{artstein-poesio-2008-survey}.

\paragraph{Locate}

Disagreement is located by asking which labels compete. For a given layer, let \(y_{ij}\) be the label that model \(j\) assigns to instance \(i\). The \emph{confusion} \(S_{u,v}\) between labels \(u\) and \(v\) counts the model pairs that split between them over all instances.
\[
S_{u,v}
=
\sum_{i}\,\sum_{j<j'}
\mathbf{1}
\!\left[
\{y_{ij},y_{ij'}\}
=
\{u,v\}
\right].
\]
We report \(S_{u,v}\) as a percentage of all model-pair comparisons, so that samples of different sizes can be compared. A pair of labels with high confusion points to a boundary problem, a missing rule, or a distinction that is too fine. A label that is confused with many others is a natural candidate for revision.

\paragraph{Diagnose}

Experts read the cases behind a recurrent confusion and assign it a diagnosis type (Table~\ref{tab:diagnosis}). Five types call for a change to the taxonomy. The other two do not. An ambiguous input calls for an adjudication guideline, and a format error calls for a change to the prompt.

\begin{table*}[t]
\centering
\footnotesize
\begin{tabular}{@{}lll@{}}
\toprule
Diagnosis & What the disagreement shows & Usual revision \\
\midrule
Boundary & Two labels overlap; no test separates them & Add a rule; clarify a definition; add examples \\
Priority & Both labels apply; no rule says which takes priority & Add a priority rule \\
Missing label & No label fits the phenomenon & Add a label \\
Broad label & One label covers different phenomena & Split the label \\
Over-fine distinction & Two labels cannot be told apart from the input & Merge or remove labels \\
\midrule
Ambiguous input & The instance itself supports several analyses & Adjudication guideline \\
Format error & The response does not follow the output format & Change the prompt \\
\bottomrule
\end{tabular}
\caption{Diagnosis types and the usual revision for each. The first five call for a change to the taxonomy.}
\label{tab:diagnosis}
\end{table*}

\paragraph{Revise and record the prediction}

The experts decide what to change. Revisions are described with nine types of change. These are to clarify a definition, add a decision rule, add a priority rule, merge labels, split a label, add a label, remove a label, rename a label, and add an example. Each revision is written into a \emph{revision record} with its diagnosis, the changes made, and a predicted target. A predicted target is either a confusion that should fall or a set of instances on which agreement should rise. The record is fixed before the revised version is annotated, in the spirit of a preregistered analysis plan. We call this \emph{prediction locking}.

After re-annotation, each target is compared before and after the revision. A target can have four outcomes. The target moves as predicted (\emph{resolve}). Disagreement moves to a neighboring boundary (\emph{relocate}). A distinction that the old label set could not express becomes visible, which can lower agreement (\emph{reveal}). Or nothing changes. Experts may also revise for reasons other than disagreement, such as coverage. The record states the reason for every revision, which keeps agreement from being raised by quietly removing distinctions.

\paragraph{Controls}

A revision changes the guideline text as well as its rules, so a gain in agreement may come from clearer wording alone. DGTR therefore includes a \emph{wording-only control}. The old version is reworded and given more examples, while its labels, decision rules, and priority rules stay the same. The gain of the full revision is compared with the gain of this control. Three further controls put the results in context. A test set is annotated under every version but is not inspected. Each model annotates the same instances twice under identical settings, which gives its intra-annotator agreement. Because versions can differ in their label sets, agreement is also computed after all versions are mapped to a shared label set.

\paragraph{Expert check}

Agreement among models is not correctness, and the scheme will be used by people. DGTR therefore includes a check by human experts. A fixed subset of the instances is labeled by experts who do not see the model output. The check measures how often the experts agree with one another and how often the model labels agree with the experts' labels. It guards against the failure that matters most, which is agreement among models rising while agreement with experts falls.

\section{Case study: Chinese grammatical error annotation}
\label{sec:case-study}

We apply DGTR retrospectively to a taxonomy of Chinese learner grammatical errors that was developed independently of this study. Resources for Chinese grammatical error correction label errors as surface edit operations on sentence pairs. Pedagogical taxonomies describe the grammatical phenomenon behind an edit, in categories that are hard to apply consistently \citep[see][for a survey]{qiu-etal-2025-chinese}. The taxonomy was designed as a bridge between the two. Many edits permit several plausible analyses, which makes the taxonomy a demanding test case. Table~\ref{tab:setup} summarizes the study design.

\begin{table}[t]
\centering
\footnotesize
\begin{tabular}{@{}L{1.5cm}L{5.65cm}@{}}
\toprule
\multicolumn{2}{@{}l}{\emph{Fixed before the controlled study}} \\
Versions &
Three dated versions of the taxonomy, T1, T2, and T3; a reworded T1 (\Tplus) as the wording-only control \\
Revisions &
20 revisions (2 from T1 to T2, 18 from T2 to T3), each recorded with its diagnosis and predicted target; 17 have a measurable target \\
Data &
MuCGEC edits; a development set of 300 edits (297 analyzed) and a test set of 200 edits (197 analyzed) \\
\midrule
\multicolumn{2}{@{}l}{\emph{Controlled study}} \\
Annotators &
Five LLMs (Claude Sonnet 5, GPT-5.6-Terra, Qwen3.7-Max, DeepSeek-V4-Pro, Kimi-K2.6) \\
Procedure &
Same edits, prompt format, decoding settings, and models for every version; only the taxonomy version varies \\
Repeated annotation &
All five models annotate twice under T1 and T3 \\
Expert check &
150 test-set edits labeled under T3 by two experts, independently and without access to model output; consensus labels after adjudication \\
\bottomrule
\end{tabular}
\caption{Design of the case study.}
\label{tab:setup}
\end{table}

\subsection{Task and labels}
\label{subsec:task-labels}

Every annotator labels the same edits under each version. An edit consists of a learner sentence, a reference correction, and the marked span that differs. Labels describe the edit relative to the correction, which separates the labeling task from error detection and from the choice of span \citep{reznicek-etal-2013-falko,bryant-etal-2017-automatic,zhang-etal-2022-mucgec}. Annotation has two stages. A screening decision first gives purely orthographic edits a separate label with a subtype. Every other edit receives a label with four layers, which are operation, domain, part of speech, and extension. The operation is missing (M, the correction inserts a word), replacement (R), unnecessary (U, the correction deletes a word), or word order (WO). The domain says whether the edit concerns the choice of a content word, the choice of a function word, or the structure of the sentence. Its three values are content-word lexical, function-word lexical, and structural. The part of speech is that of the edited word. The extension is optional and records a grammatical phenomenon such as aspect, modality, negation, classifiers, or a special construction.

Example (1) is from the development set.

\begin{quote}
\small
\noindent\llap{(1)\hspace{0.5em}}%
\begin{tabular}[t]{@{}l@{\hspace{0.5em}}l@{}}
Learner: & \ldots\zh{父母和子女\underline{\phantom{的}}看法是不同的。}\\
Correction: & \ldots\zh{父母和子女\underline{的}看法是不同的。}
\end{tabular}\\
`\ldots the views of parents and children are different.'\\
Edit: \(\varnothing\) \(\rightarrow\) \zh{的} \textit{de}
\end{quote}

\noindent The correction inserts the particle \zh{的} \textit{de}, which links the modifier \zh{父母和子女} \textit{fùmǔ hé zǐn\v{\"u}} `parents and children' to the noun \zh{看法} \textit{kànfǎ} `views'. Under T1 all five models label the inserted word a particle, but they split on the domain. Three choose structural and two choose function-word lexical. T1 calls an insertion structural when it affects the structure of the sentence, which leaves the decision to the annotator. T2 states that every insertion, deletion, and reordering is structural, and all five models then assign the same label.

\subsection{Versions and study timeline}
\label{subsec:versions}

The three versions share this label structure and differ in their label sets and rules. T1 leaves the domain to judgment, has three lexical sub-labels (near-synonym, collocation, and coinage) that are too fine, and lacks labels for modality and classifiers. T2 removes the sub-labels and assigns every insertion, deletion, and reordering to the structural domain, while the domain of a replacement is still left to judgment. T3 makes the domain rule fully explicit, adds the missing labels, and adds rules for complex edits. A complex edit is one whose surface form hides its operation, such as a moved phrase that appears as a deletion plus an insertion. The control, T1 reworded, keeps the labels and rules of T1 and changes only wording and examples. There are 2 revisions between T1 and T2 and 18 between T2 and T3. Together they use all nine types of change and all five diagnosis types that call for a change to the taxonomy.

The study is retrospective. The revisions had already been made, and the controlled annotation then tested them. The versions are dated drafts from the development of the taxonomy, which relied on expert judgment and informal trials with LLMs. Before any controlled annotation, the taxonomy designer wrote each of the 20 revisions into the revision record, with one or two diagnosis types, the changes made, and the predicted target. The diagnoses follow the recorded reason for each revision. The revision record, the guideline texts of the four versions, and the two samples were then fixed, and the five models annotated both samples under every version.

\subsection{Data and evaluation}
\label{subsec:data-evaluation}

The edits come from the MuCGEC development split \citep{zhang-etal-2022-mucgec}, using the first reference correction of each sentence. They were extracted with a linguistically informed Chinese adaptation of alignment-based error annotation \citep{gu-etal-2025-improving,qiu-etal-2025-multilingual}. After extraction errors are removed, 4,426 edits remain. From these we drew two stratified samples that share no edits, a development set of 300 edits and a test set of 200. The development set is the sample we inspected when analyzing the results, and the examples in this paper come from it. The test set was only scored. Stratification oversamples the classes of edits that are hard to label, so both sets are harder than the corpus as a whole. Three edits in each set later proved to be extraction errors and are excluded, which leaves 297 and 197 edits. Appendix~\ref{sec:app-details} documents the sampling, the annotation procedure, and the versions.

Agreement among the five models is reported for each layer and for the full label. Where a label was renamed between versions, its T3 name is used throughout. Differences between versions are tested with a paired bootstrap that resamples whole sentences, so that edits from one sentence stay together. A change is reported as significant when its 95\% interval excludes zero. Each predicted target is compared before and after its revision, on both sets.

For the expert check, two of the authors labeled 150 test-set edits under the T3 guideline. One was the taxonomy designer, and the other was an expert who had no part in the design. They worked independently and saw no model output. Agreement between the two experts is computed on these independent labels. The experts then adjudicated their differences to produce consensus labels, with which the model labels are compared.

\section{Results}
\label{sec:results}

\begin{table*}[t]
\centering
\footnotesize
\setlength{\tabcolsep}{5pt}
\begin{tabular}{l ccc@{\hskip 14pt}c @{\hskip 26pt} ccc@{\hskip 14pt}c}
\toprule
& \multicolumn{4}{c@{\hskip 26pt}}{Development set (297 edits)} & \multicolumn{4}{c}{Test set (197 edits)} \\
\cmidrule(r{26pt}){2-5} \cmidrule(){6-9}
Layer & T1 & T2 & T3 & \Tplus & T1 & T2 & T3 & \Tplus \\
\midrule
Screening                         & 0.93 & 0.92 & 0.91 & 0.90 & 0.95 & 0.92 & 0.94 & 0.96 \\
Orthographic label                & 0.80 & 0.66 & 0.83 & 0.81 & 0.80 & 0.58 & 0.83 & 0.72 \\
Operation                         & 0.92 & 0.93 & 0.92 & 0.90 & 0.93 & 0.91 & 0.92 & 0.91 \\
Domain                            & 0.60 & 0.76 & 0.83 & 0.66 & 0.64 & 0.79 & 0.82 & 0.69 \\
Part of speech                    & 0.82 & 0.81 & 0.87 & 0.81 & 0.85 & 0.84 & 0.86 & 0.83 \\
Extension                         & 0.68 & 0.76 & 0.78 & 0.74 & 0.70 & 0.74 & 0.81 & 0.75 \\
Lexical sub-label\(^{\dagger}\)   & 0.63 & ---  & ---  & 0.60 & 0.62 & ---  & ---  & 0.49 \\
\midrule
Full label                        & 0.52 & 0.68 & 0.72 & 0.59 & 0.56 & 0.68 & 0.73 & 0.62 \\
Full label, shared label set      & 0.54 & 0.68 & 0.73 & 0.60 & 0.60 & 0.69 & 0.75 & 0.64 \\
\midrule
Observed agreement, full label (\%) & 52.6 & 68.5 & 72.4 & 59.5 & 56.7 & 69.2 & 73.7 & 62.8 \\
All five models agree (\%)        & 24.2 & 48.8 & 51.2 & 35.4 & 29.9 & 47.7 & 55.3 & 39.1 \\
\bottomrule
\end{tabular}
\caption{Inter-annotator agreement among the five models (Fleiss' \(\kappa\)) by label layer. \Tplus\ is the reworded T1, the wording-only control. \(^{\dagger}\)Krippendorff's \(\alpha\), because not every model assigns a sub-label. The sub-labels exist only under T1 and \Tplus.}
\label{tab:agreement}
\end{table*}

\subsection{Disagreement under the initial version}
\label{subsec:results-initial}

Under T1 the five models agree on the full label in 52.6\% of pairwise comparisons on the development set (\(\kappa=0.52\), Table~\ref{tab:agreement}), and all five agree on 24\% of edits. The disagreement is concentrated. Of the 93 pairs of labels that are confused at least once, seven account for 53\% of all confusion. The two largest involve the structural domain. They are function-word lexical versus structural (12.7\% of model-pair comparisons) and content-word lexical versus structural (5.2\%). Agreement is lowest on the domain layer (\(\kappa=0.60\)), the lexical sub-labels (\(\alpha=0.63\)), and the extension layer (0.68).

This is where the revision record had placed the defects. The domain was diagnosed as a boundary and priority problem, because T1 leaves it to judgment. The models do not judge at random. Each is fairly consistent with itself (intra-annotator \(\kappa\) between 0.69 and 0.76). But the share of insertions, deletions, and reorderings that a model assigns to the structural domain ranges from 63\% to 97\% across the five. Stable but different readings are what a vague rule produces. The lexical sub-labels were diagnosed as an over-fine distinction. Even when two models both assign a sub-label, they choose different ones in 22\% of cases, and on 14 edits only one of the five assigns a sub-label.

\subsection{Agreement across versions}
\label{subsec:results-agreement}

\begin{figure}[t]
\centering
\includegraphics[width=\columnwidth]{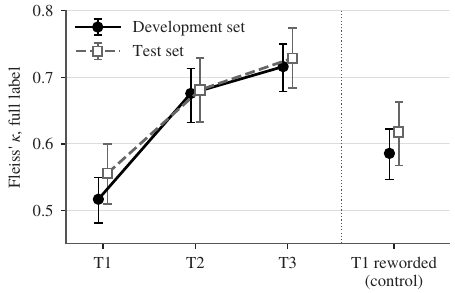}
\caption{Agreement among the five models on the full label, with 95\% bootstrap confidence intervals.}
\label{fig:agreement}
\end{figure}

Agreement rises with each version (Figure~\ref{fig:agreement}). On the full label, \(\kappa\) rises from 0.52 under T1 to 0.68 under T2 and 0.72 under T3 on the development set, and from 0.56 to 0.68 to 0.73 on the test set. The share of edits on which all five models agree roughly doubles. Most of the gain comes from the first step, which has only two revisions. It gives 0.16 of the 0.20 gain in \(\kappa\) on the development set, and 0.12 of 0.17 on the test set. The 18 second-step revisions address the remaining disagreement.

The gain is largest where the rules were vague. Domain agreement rises from \(\kappa=0.60\) to 0.83 on the development set and from 0.64 to 0.82 on the test set. Under T1 the models place 83\% of insertions, deletions, and reorderings in the structural domain. Under T2, which states this as a rule, they do so 99.5\% of the time (99.6\% on the test set). Extension agreement also rises. Part-of-speech agreement rises mainly at T3, which adds conventions for multi-word spans. Screening and operation are high throughout.

\paragraph{Wording versus rules}

Rewording alone helps, but less than revising the rules. The reworded T1 raises \(\kappa\) on the full label by 0.07 on the development set, against 0.16 for T2 (Figure~\ref{fig:agreement}). On the test set the gains are 0.06 and 0.12. Rewording thus accounts for 43\% and 49\% of the first-step gain. For the lexical sub-labels, rewording lowers agreement (\(\alpha\) falls from 0.63 to 0.60 and from 0.62 to 0.49), so wording was not what made them hard to apply.

\begin{table}[t]
\centering
\footnotesize
\begin{tabular}{l l cc cc}
\toprule
& & \multicolumn{2}{c}{Dev} & \multicolumn{2}{c}{Test} \\
\cmidrule(lr){3-4} \cmidrule(lr){5-6}
Version & Model & \% & \(\kappa\) & \% & \(\kappa\) \\
\midrule
T1 & Claude & 73.4 & 0.73 & 74.1 & 0.73 \\
T1 & GPT & 76.1 & 0.76 & 76.1 & 0.75 \\
T1 & Qwen & 73.4 & 0.73 & 81.7 & 0.81 \\
T1 & DeepSeek & 69.4 & 0.69 & 72.6 & 0.72 \\
T1 & Kimi & 71.7 & 0.71 & 66.0 & 0.65 \\
\midrule
T3 & Claude & 84.2 & 0.84 & 86.8 & 0.86 \\
T3 & GPT & 84.2 & 0.84 & 81.7 & 0.81 \\
T3 & Qwen & 88.6 & 0.88 & 86.8 & 0.86 \\
T3 & DeepSeek & 80.1 & 0.80 & 77.2 & 0.76 \\
T3 & Kimi & 83.5 & 0.83 & 85.3 & 0.85 \\
\bottomrule
\end{tabular}
\caption{Intra-annotator agreement on the full label, as observed agreement (\%) and \(\kappa\) between two identical runs of the same model.}
\label{tab:intra}
\end{table}

\paragraph{Checks}

Four checks support these results. First, the two sets share no edits, but some sentences contribute edits to both. On the 132 test-set edits from sentences that contribute nothing to the development set, \(\kappa\) rises from 0.54 to 0.72. Second, when all versions are mapped to a shared label set, \(\kappa\) rises from 0.54 to 0.73 and from 0.60 to 0.75. The 95\% confidence interval of every step between versions excludes zero. Third, each model agrees more with itself under T3 than under T1 (Table~\ref{tab:intra}). Intra-annotator \(\kappa\) rises from 0.69--0.76 to 0.80--0.88 on the development set and from 0.65--0.81 to 0.76--0.86 on the test set. Under T3 the five models agree with one another about as well as each agreed with itself under T1. Fourth, of 15,000 annotations, nine use a label outside the label set of their version, none of them under T3. Every response followed the output format after at most one retry.

\subsection{Revision outcomes}
\label{subsec:results-outcomes}

\begin{table*}[t]
\centering
\scriptsize
\setlength{\tabcolsep}{3pt}
\newcommand{\tto}{\,\(\to\)\,}
\newcommand{\stk}[1]{\begin{tabular}[t]{@{}l@{}}#1\end{tabular}}
\newcommand{\stc}[1]{\begin{tabular}[t]{@{}c@{}}#1\end{tabular}}
\begin{tabular}{@{}r L{5.6cm} L{2.3cm} l c c@{}}
\toprule
& & & & \multicolumn{2}{c}{Before \(\to\) after} \\
\cmidrule(l){5-6}
& Problem in the earlier version & Diagnosis & Predicted change & Dev & Test \\
\midrule
\multicolumn{6}{@{}l}{\emph{All targets moved as predicted on the development set (7 revisions)}} \\
1 & Three lexical sub-labels too fine to apply & over-fine distinction & \stk{\(\uparrow\) sub-label, open-class edits (\(n\) = 50/33)\\\(\downarrow\) lexical sub-label vs.\ no extension} & \stc{78.8\tto ---\\4.6\tto 0.0} & \stc{76.2\tto ---\\5.5\tto 0.0} \\
\addlinespace[1.5pt]
2 & Domain of insertions and deletions left to judgment & boundary, priority & \stk{\(\downarrow\) content word vs.\ structural\\\(\uparrow\) domain, open-class edits (\(n\) = 50/33)} & \stc{5.2\tto 3.5\\85.6\tto 90.5} & \stc{4.8\tto 5.3\\84.5\tto 85.0} \\
\addlinespace[1.5pt]
3 & Domain of replacements left to judgment & boundary, priority & \stk{\(\downarrow\) function word vs.\ structural\\\(\downarrow\) content word vs.\ structural} & \stc{3.9\tto 1.8\(^{*}\)\\3.5\tto 2.5} & \stc{2.4\tto 2.7\\5.3\tto 2.8\(^{*}\)} \\
\addlinespace[1.5pt]
5 & No label for missing or redundant punctuation & missing label & \stk{\(\uparrow\) screening, punctuation edits (\(n\) = 19/13)} & \stc{96.8\tto 97.9} & \stc{96.9\tto 100} \\
\addlinespace[1.5pt]
7 & No classifier label & missing label & \stk{\(\uparrow\) extension, classifier edits (\(n\) = 7/3)} & \stc{85.7\tto 94.3} & \stc{53.3\tto 100} \\
\addlinespace[1.5pt]
8 & Argument and construction labels listed as one & boundary & \stk{\(\downarrow\) argument vs.\ construction label} & \stc{0.1\tto 0.0} & \stc{0.4\tto 0.0} \\
\addlinespace[1.5pt]
16 & Scope of the argument label not stated & boundary & \stk{\(\downarrow\) argument label vs.\ no extension} & \stc{3.3\tto 2.0\(^{*}\)} & \stc{3.7\tto 0.6\(^{*}\)} \\
\midrule
\multicolumn{6}{@{}l}{\emph{Some targets moved as predicted on the development set (4 revisions)}} \\
12 & Insertions and deletions presented as replacements & priority, boundary & \stk{\(\downarrow\) missing vs.\ replacement\\\(\downarrow\) replacement vs.\ unnecessary} & \stc{2.1\tto 2.1\\1.4\tto 1.0} & \stc{2.3\tto 2.6\\1.0\tto 0.8} \\
\addlinespace[1.5pt]
14 & Multi-word rewordings have no default analysis & broad label, boundary & \stk{\(\downarrow\) content word vs.\ structural\\\(\downarrow\) content word vs.\ function word\\\(\downarrow\) verb vs.\ unspecified part of speech\\\(\uparrow\) full label, multi-token edits (\(n\) = 45/29)} & \stc{3.5\tto 2.5\\2.9\tto 3.7\\2.1\tto 1.5\\48.0\tto 52.7} & \stc{5.3\tto 2.8\(^{*}\)\\1.8\tto 2.2\\2.4\tto 3.2\\50.7\tto 66.6} \\
\addlinespace[1.5pt]
15 & Part of speech of multi-word spans and of words without a stated tag & boundary, over-fine distinction & \stk{\(\downarrow\) verb vs.\ unspecified part of speech\\\(\downarrow\) noun vs.\ unspecified part of speech\\\(\downarrow\) noun vs.\ particle} & \stc{2.1\tto 1.5\\2.5\tto 2.4\\0.4\tto 0.5} & \stc{2.4\tto 3.2\\2.3\tto 0.8\(^{*}\)\\0.0\tto 0.2} \\
\addlinespace[1.5pt]
17 & Punctuation changed together with words & priority & \stk{\(\downarrow\) orthographic vs.\ grammatical edit\\\(\uparrow\) screening, punctuation edits (\(n\) = 19/13)} & \stc{1.0\tto 1.1\\96.8\tto 97.9} & \stc{1.2\tto 0.9\\96.9\tto 100} \\
\midrule
\multicolumn{6}{@{}l}{\emph{No target moved as predicted on the development set (6 revisions)}} \\
4 & Word-order label also used for character order & broad label & \stk{\(\uparrow\) full label, reordering edits (\(n\) = 5/4)} & \stc{56.0\tto 40.0} & \stc{30.0\tto 47.5} \\
\addlinespace[1.5pt]
6 & No modality label & missing label & \stk{\(\uparrow\) extension, modal edits (\(n\) = 12/11)} & \stc{100\tto 95.0} & \stc{100\tto 92.7} \\
\addlinespace[1.5pt]
9 & No test for which adverbs are function words & boundary & \stk{\(\downarrow\) content word vs.\ function word} & \stc{2.9\tto 3.7} & \stc{1.8\tto 2.2} \\
\addlinespace[1.5pt]
10 & No rule for changes spread over several positions & priority, boundary & \stk{\(\downarrow\) missing vs.\ replacement\\\(\downarrow\) replacement vs.\ word order} & \stc{2.1\tto 2.1\\0.0\tto 0.0} & \stc{2.3\tto 2.6\\0.6\tto 0.0\(^{*}\)} \\
\addlinespace[1.5pt]
11 & Word-level or construction-level label for a word that a construction requires & priority & \stk{\(\downarrow\) additive vs.\ focus label\\\(\downarrow\) degree label vs.\ no extension} & \stc{0.0\tto 0.0\\0.9\tto 0.9} & \stc{0.0\tto 0.0\\0.7\tto 1.1} \\
\addlinespace[1.5pt]
13 & Order in which the rules for moved material apply & priority & \stk{\(\downarrow\) replacement vs.\ word order\\\(\downarrow\) missing vs.\ word order\\\(\uparrow\) full label, reordering edits (\(n\) = 5/4)} & \stc{0.0\tto 0.0\\0.5\tto 0.9\\56.0\tto 40.0} & \stc{0.6\tto 0.0\(^{*}\)\\0.4\tto 0.3\\30.0\tto 47.5} \\
\bottomrule
\end{tabular}
\caption{Predicted targets of the 17 revisions, grouped by outcome on the development set. \(\downarrow\) is a confusion between two labels that the revision predicts will fall, in \% of model-pair comparisons. \(\uparrow\) is agreement on one layer for a set of \(n\) edits (development/test) that it predicts will rise, in \%. Revisions 1 and 2 lead from T1 to T2 and the others from T2 to T3. After revision 1 the sub-labels no longer exist (---). \(^{*}\)Significant change. Sets of fewer than ten edits are not tested.}
\label{tab:outcomes}
\end{table*}

Seventeen of the 20 revisions have a measurable predicted target (Table~\ref{tab:outcomes}). The other three are a renamed label, a formatting rule, and added examples. For 7 of the 17 revisions, every target moves in the predicted direction on the development set. For 4, some targets do, and for 6, none does. On the test set the counts are 8, 6, and 3. The 17 revisions share 24 distinct targets. Of these, 14 move in the predicted direction on the development set and 15 on the test set.

The targets differ greatly in size. Half of the second-step targets are small, either a confusion below 1\% of model-pair comparisons or a set of fewer than 20 edits. Two predicted confusions do not occur on the development set at all, so they cannot fall and are counted as not as predicted. The direction of the small targets often differs between the two sets, and few changes are significant. Leaving aside one confusion that disappears because its label was removed, two targets on the development set and four on the test set change significantly. All six changes are in the predicted direction. Among the targets that move against their prediction on both sets, two stand out. They are the relocate and reveal cases below.

\begin{figure*}[t]
\centering
\includegraphics[width=0.92\textwidth]{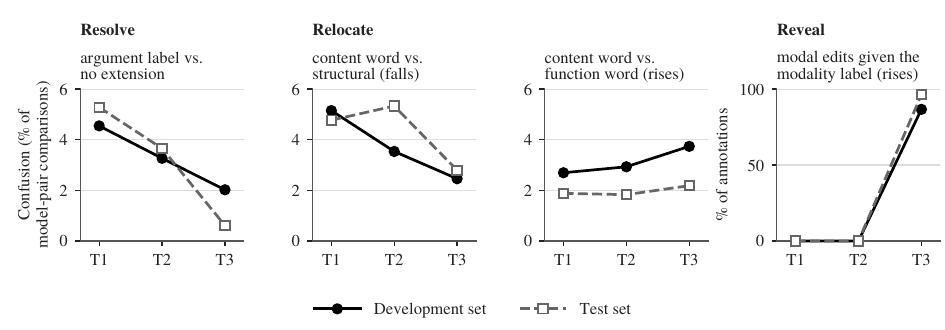}
\caption{Revision outcomes. Under Resolve, a predicted confusion falls on both sets. Under Relocate, one confusion falls and a neighboring one rises. Under Reveal, no modality label exists before T3, and once it exists the models use it for most of their annotations of the modal edits, while agreement on these edits falls from 100\% to 95.0\% and 92.7\%.}
\label{fig:outcomes}
\end{figure*}

\paragraph{Resolve}

The clearest case is the argument label, which marks a misplaced or doubled subject or object. T2 did not state when it applies, and the models split between the argument label and no extension. T3 states its scope, and the confusion falls from 3.3\% to 2.0\% on the development set and from 3.7\% to 0.6\% on the test set, a significant fall on both sets (Figure~\ref{fig:outcomes}). The confusion between the function-word and structural domains also falls as predicted in the second step on the development set (3.9\% to 1.8\%), though not on the test set. Its largest fall came in the first step, from 12.7\% to 3.9\% and from 12.3\% to 2.4\%. That fall was not a recorded prediction. The target of the revision was the confusion between content words and the structural domain, and the same rule also settled the function words. The lexical sub-labels were removed, so the confusion around them disappears. Agreement on the extension layer, to which they belonged, rises.

\paragraph{Relocate}

One confusion grew. After T3 states that a replacement is never structural, the confusion between the two lexical domains rises from 2.9\% to 3.7\% on the development set and from 1.8\% to 2.2\% on the test set (Figure~\ref{fig:outcomes}). Neither rise is significant, but both sets move the same way, and over the same step the confusion between content words and the structural domain falls. Part of the disagreement appears to have moved to the neighboring boundary.

\paragraph{Reveal}

Adding a missing label can lower agreement. Under T2 there is no modality label, so every model assigns no extension to the modal edits, and agreement on them is 100\%. T3 adds the label. The models use it in 87\% and 96\% of their annotations of these edits (Figure~\ref{fig:outcomes}), and agreement falls to 95.0\% and 92.7\%. The earlier agreement reflected the absence of a choice. The classifier label, added in the same way, moves as predicted. Agreement on classifier edits rises on both sets, though these are only 7 and 3 edits.

\paragraph{No change}

One larger target did not move. Two revisions aimed at the confusion between the missing and replacement operations, and it stays where it was. It is 2.1\% before and after on the development set, and 2.3\% and 2.6\% on the test set. It arises in complex edits.

\subsection{Expert check of the final version}
\label{subsec:results-expert}

\begin{table}[t]
\centering
\footnotesize
\begin{tabular}{@{}p{4.75cm}p{2.3cm}@{}}
\toprule
Measure under T3 & Result \\
\midrule
\multicolumn{2}{@{}l}{\emph{Agreement between the two experts}} \\
Full label & 60\% (\(\kappa=0.59\)) \\
Screening, operation, domain & 93--97\% \\
\midrule
\multicolumn{2}{@{}l}{\emph{Agreement with the expert consensus}} \\
Five models, mean & 71\% \\
Majority label of the five models & 76\% (\(\kappa=0.75\)) \\
\midrule
\multicolumn{2}{@{}l}{\emph{Same comparison for labels assigned under T2}} \\
Five models, mean & 57\% \\
Majority label of the five models & 61\% (\(\kappa=0.60\)) \\
\bottomrule
\end{tabular}
\caption{Expert check on 150 test-set edits. Agreement between the experts uses their independent labels (Cohen's \(\kappa\)). The consensus labels were produced by adjudicating their differences.}
\label{tab:expert}
\end{table}

The two experts agree on 60\% of full labels (Cohen's \(\kappa=0.59\)) and on 93--97\% of the screening, operation, and domain labels (Table~\ref{tab:expert}). Of their 60 disagreements, 27 were cases in which one expert had misapplied an explicit rule or left a label blank, and 5 were substantive differences. The rest concerned conventions for labels and complex edits. The five models agree with the consensus labels on 71\% of edits on average, and the majority label of the five agrees on 76\% (\(\kappa=0.75\)). The consensus lists a second acceptable label for 19 edits, and counting it as a match raises the average to 75\%. Labels assigned under T2, renamed to their T3 equivalents, agree with the consensus less often (57\% on average, 61\% for the majority label). The consensus was made under T3, and eleven of its 150 labels do not exist under T2.

The 60\% between the experts and the 71\% between the models and the consensus are not directly comparable. The experts' agreement compares two independent sets of labels, while the consensus came from settling those differences. Under T3 the models agree with one another, the experts agree on the major layers, and the models agree with the experts. The moderate full-label agreement comes mainly from misapplied rules and differing conventions, not from different analyses of the error.

\section{Discussion}
\label{sec:discussion}

In the case study, the defects diagnosed in the revision record appeared as concentrated disagreement among the models, and agreement rose with each version on both samples. More than half of the targets moved as predicted on each set, and every significant change was in the predicted direction. Two targets that moved against their prediction on both sets stand out. In one, disagreement appears to have moved to a neighboring boundary. In the other, adding a missing label exposed a distinction that the old label set could not express.

The disagreements that remain under T3 show where a further round would start. The explicit rules that raised agreement among the models were also the rules that the second expert most often misapplied at first. This shows where annotators need training on the guideline. Complex edits, on which the experts' conventions differed, are also where one predicted target did not move for the models. These conclusions needed 15,000 model annotations and one blind check of 150 edits by two experts, not a new round of human annotation for every version.

Agreement is a measure, not the objective. It can rise when a revision collapses a meaningful distinction, or when a gap in the label set leaves annotators with no choice. For this reason the experts are part of the method. They decide whether a distinction should exist. The revision record shows when a distinction is kept even though it lowers agreement. And the expert check tests whether agreement among models rose while agreement with experts fell. Under T3 it did not. Model labels agree with the expert consensus more often than labels assigned under T2. The wording-only control shows that half or more of the first gain came from changed rules, not from clearer wording.

Whether model disagreement is equally diagnostic for other kinds of annotation is an open question. In subjective or culturally dependent tasks, recurrent disagreement may reflect legitimate variation and not a defect \citep{plank-2022-problem}. In every case experts decide whether a pattern of disagreement should lead to a revision.

More broadly, the results extend the view of label variation as signal from human annotators to model panels, and apply it to the scheme itself. Scheme design has always been iterative. What each iteration lacked was evidence that did not require another round of expert annotation. DGTR supplies that evidence as predictions that can fail, turning disagreement from a reliability problem into a guide for revision.

\section{Related work}
\label{sec:related}

Two recent methods also revise annotation instructions from model output. \citet{kim-etal-2026-refining} have an LLM annotate a development set under existing guidelines, compare its output with gold annotations, and refine the guidelines over several rounds so that the model comes closer to the gold standard. \citet{kim-yoon-2026-diziner} have several LLMs annotate the same texts for named entity recognition. A supervisor model then analyzes where they disagree and rewrites the task instructions. Both aim at better model output under a label set that stays fixed. DGTR asks whether the label set and its rules are sound, and leaves the decision to revise with human experts. Its wording-only control shares the setting of these methods, since the labels and rules stay fixed and only the instructions change. In the case study that setting accounts for 43\% and 49\% of the first gain in agreement, and the rest required changes to labels and rules.

The taxonomy studied here was developed to bring together two ways of describing Chinese learner errors. Grammatical error correction in NLP works from a learner sentence and its correction. Benchmarks such as MuCGEC \citep{zhang-etal-2022-mucgec} provide the sentence pairs, and tools in the style of ERRANT label each edit by operation and part of speech \citep{bryant-etal-2017-automatic,gu-etal-2025-improving}. Such labels are stable and comparable across large datasets, but they do not name the grammatical phenomenon. Chinese pedagogical grammar starts from that phenomenon. It offers detailed accounts of grammatical items and constructions, such as aspect, comparison, passives, and the \zh{把} \textit{b\v{a}} construction \citep{dazhong-2020-analysis}. These accounts give richer diagnoses but lack a consistent form for corpus annotation. The taxonomy keeps the edit, the operation, and the part of speech of the first. It adds a domain and an optional extension for the functional and constructional distinctions of the second.

\section{Conclusion}

The present study introduced Disagreement-Guided Taxonomy Refinement, an expert-led method that treats recurrent disagreement among LLM annotators as diagnostic evidence about the taxonomy itself. In a retrospective case study, defects diagnosed in the revision record appeared as concentrated disagreement among five models. The experts' revisions raised agreement on two samples that played no part in them, and a blind check by two experts supported the final version. The division of labor is the method's core. Models probe, at scale and on demand, and experts decide which distinctions are worth keeping.

\pdfbookmark[1]{Limitations}{sec:limitations}
\section*{Limitations}
\label{sec:limitations}

\paragraph{Retrospective measurement of a real development} The taxonomy revisions preceded the controlled study. The versions are dated drafts, and the reason for each revision was on record. The revision record with its predictions, the wording-only control, and the two samples were prepared afterward, before any controlled annotation. The study therefore tests whether the recorded diagnoses and predictions hold up under controlled measurement. It does not show that a DGTR process run from the start would have produced the same revisions. The revisions between two versions were tested together, so an effect cannot be tied to a single rule. Prospective use in other taxonomy-development settings is needed to establish generality.

\paragraph{Researcher-role overlap} One author led the design of the taxonomy versions and wrote the diagnoses, and no second person assigned diagnoses independently. Both experts who conducted the expert check were authors. One was the taxonomy designer, and the other was not involved in taxonomy design. They labeled independently and saw neither the model output nor each other's labels. The consensus labels remain a reference produced by the authors, not an independent validation. The experts' independent labels and their adjudication worksheet are released. Replication with external experts would provide a stronger check.

\paragraph{``Final'' is final only within this study} T3 is the last version studied, not a finished taxonomy. Disagreement remains, especially on complex edits. Continued iteration is part of DGTR. Whether the taxonomy improves correction systems or feedback to learners is a question for future work, once the taxonomy is finalized.

\pdfbookmark[1]{Ethical considerations}{sec:ethics}
\section*{Ethical considerations}
\label{sec:ethics}

No external annotators or other new participants were recruited for this study. The expert check was carried out by two of the authors, both with backgrounds in linguistics and natural language processing. 

The study reuses the previously released MuCGEC data and collected no new learner data. MuCGEC is publicly released for research use. Our release redistributes only derived edit-level annotations of its development split, together with our own code and materials.

\pdfbookmark[1]{References}{sec:references}
\bibliography{ref2}

\appendix

\section{Data, procedure, and taxonomy versions}
\label{sec:app-details}

\paragraph{Data} The MuCGEC development split yields 4,545 edits, after removing 58 sentences whose first reference is an annotator's comment and not a correction. Of these edits, 119 are extraction errors, which leaves 4,426 as the population for sampling. Table~\ref{tab:strata} gives the allocation of the two samples over eight strata and the share of each stratum in the population.

\begin{table}[t]
\centering
\scriptsize
\begin{tabular}{l rr rr}
\toprule
& \multicolumn{2}{c}{Sampled edits} & \multicolumn{2}{c}{Population} \\
\cmidrule(lr){2-3} \cmidrule(lr){4-5}
Stratum & Dev & Test & Edits & Share \\
\midrule
Orthographic similarity & 25 & 17 & 526 & .119 \\
Punctuation             & 20 & 13 & 536 & .121 \\
Character or word order & 5  & 4  & 11  & .002 \\
Structural particle     & 45 & 30 & 227 & .051 \\
Other closed-class word & 70 & 47 & 551 & .124 \\
Other: open-class       & 50 & 33 & 1{,}353 & .306 \\
Other: closed-class     & 40 & 27 & 566 & .128 \\
Other: mixed or multi-token & 45 & 29 & 656 & .148 \\
\bottomrule
\end{tabular}
\caption{Sampling strata, with the edits sampled for each set and the 4,426 edits of the population.}
\label{tab:strata}
\end{table}

\paragraph{Models and prompt} The five models are Claude Sonnet 5 (Anthropic), GPT-5.6-Terra (OpenAI), Qwen3.7-Max, DeepSeek-V4-Pro, and Kimi-K2.6. Model versions were fixed for the whole study. Claude and GPT offer no temperature setting, and GPT was run at medium reasoning effort. The other three models were run at temperature 0. Output length limits were set for each model in a pilot so that no response was cut off. No other setting was tuned. The system prompt is the guideline text of the version, followed by a fixed description of the output format. The user message gives the learner sentence with the edit span marked, the reference correction, and a description of the edit, and asks for one JSON object. Apart from the guideline text, the prompts are identical for all versions.

\paragraph{Reading the responses} Responses are cleaned by fixed rules only. Letter case and separators are normalized, and a fixed table maps variant tag names to the part-of-speech labels. A response that cannot be read is requested once more. All 15,000 annotations could be read after at most one retry. Labels outside the label set of the version are kept and counted. There are nine, namely eight uses of a label for missing punctuation under versions that lack it and one classifier label under T1. None occurs under T3, whose label set has both.

\paragraph{Versions} Table~\ref{tab:versions} summarizes the differences between the versions, using the label names of the released guidelines. The rules for complex edits are called packaging rules there.

\begin{table*}[t]
\centering
\footnotesize
\setlength{\tabcolsep}{4pt}
\begin{tabular}{@{}L{2.0cm} L{3.1cm} L{1.9cm} L{3.3cm} L{4.6cm}@{}}
\toprule
& T1 & T1 reworded (control) & T2 & T3 \\
\midrule
Operations & M, R, U, WO (WO also for character order) & = T1 & = T1 & M, R, U, WO; CO (character order, orthographic only) \\
Domains & LEX-CONT, LEX-FUNC, SYNT & = T1 & = T1 & LEX-CONT, LEX-FUNC, STRUCT \\
Domain rule & judgment for R and for M/U (``affecting structure'') & = T1 & M/U/WO are SYNT by rule; R by judgment & explicit: M/U/WO are STRUCT; R is never STRUCT; closed list of function adverbs \\
Orthographic labels & R:ORTH, WO:ORTH; no label for missing or redundant punctuation & = T1 & = T1 & R:ORTH, CO:ORTH, M:ORTH, U:ORTH \\
Lexical sub-labels & LEX:syn, LEX:colloc, LEX:coinage & = T1 & removed & --- \\
Extension labels & 15 (incl.\ LEX; no MOD, no CLF; ARG and CONST listed as one) & = T1 & 14 (LEX removed) & 16 (MOD and CLF added; ARG and CONST separated, with priority and naming rules) \\
Rules for complex edits & none & none & none & ordered procedure: word-order test, containment, movement mixed with other changes, fragments of a larger rewording, multi-token rewordings \\
Part-of-speech conventions & label set only & = T1 & = T1 & label of the corrected side; head rule; conventions for pronouns, pro-forms, localizers, numeral plus classifier, light verbs \\
Use of extension labels & --- & --- & --- & priority among construction labels; scope of ARG; no extension by default \\
Worked examples & 22 & 30 & 19 & 26 (10 on complex edits and difficult cases) \\
\bottomrule
\end{tabular}
\caption{The taxonomy versions. ``= T1'' marks parts identical to T1. The reworded T1 differs from T1 only in clarified wording and added examples.}
\label{tab:versions}
\end{table*}

\section{Declaration of AI assistance in research and writing}
\label{sec:app-ai}

During the preparation and revision of this work, the authors used OpenAI ChatGPT and Anthropic Claude to assist with language editing, sentence restructuring, and manuscript organization. The same tools assisted with organizing and checking the analysis code and with the repository documentation. The authors reviewed and edited all AI-assisted content, verified the analyses and the reported results, and take full responsibility for the content of the article.

\end{document}